\pdfoutput=1
\documentclass[10pt,twocolumn,letterpaper]{article}

\usepackage{arxiv}

\usepackage[T1]{fontenc} %

\usepackage{microtype}

\definecolor{linkblue}{rgb}{0.21,0.49,0.74}
\usepackage[pagebackref,breaklinks,colorlinks,allcolors=linkblue]{hyperref}
\usepackage{comment}

\title{Piece by Piece: Automatic Multimodal Registration of Unplaced Image Tiles}

\makeatletter
\@ifundefined{ltx@authors@oneline}{%
\author{Alex Saraev$^{1}$ \qquad John K. Delaney$^{2}$ \qquad Martin C. Fischer$^{3}$ \qquad Shira Faigenbaum-Golovin$^{1}$\\[6pt]
{\normalsize $^{1}$Bar-Ilan University \qquad $^{2}$The National Gallery of Art \qquad $^{3}$Duke University}
}
}{%
\author{Alex Saraev\\ Bar-Ilan University
\and John K. Delaney\\ The National Gallery of Art
\and Martin C. Fischer\\ Duke University
\and Shira Faigenbaum-Golovin\\ Bar-Ilan University}
}
\makeatother

\hypersetup{pdftitle={Piece by Piece: Automatic Multimodal Registration of Unplaced Image Tiles},
  pdfauthor={Alex Saraev, John K. Delaney, Martin C. Fischer, Shira Faigenbaum-Golovin}}

\begin{document}
\maketitle
\begin{abstract}
We address the problem of registering infrared image tiles to a high-resolution color image, without known tile positions or lens distortion. Infrared reflectography, widely used in cultural heritage imaging, reveals artists' preparatory sketches through reduced absorption and scattering of paint in the near and shortwave infrared. Comparing the underdrawing with the painted surface requires precise alignment, which is challenging because cross-modal contrast differences make conventional feature matching unreliable. Moreover, hundreds of overlapping small infrared images (tiles) must be aligned to sub-pixel precision to the color image. We propose a fully automatic, coarse-to-fine registration framework with three contributions. First, we investigate representations from the pretrained vision foundation model DINOv2 and find that intermediate-layer features substantially outperform final-layer features for cross-modal localization; combined with an off-the-shelf dense matcher (eLoFTR), they localize and align tiles without domain-specific training. Second, we introduce a lens distortion calibration that needs no calibration target and recovers one lens distortion model shared by all tiles from cross-modal matches, and a global optimization that refines all tiles jointly from these matches and tile overlaps. Third, we develop a quantitative evaluation strategy based on withheld image regions, which enables parameter selection and assessment without ground-truth correspondences. Experiments on three paintings from the 16th, 17th and 20th centuries place all 99, 148 and 150 infrared tiles, and lens correction reduces the median alignment error in withheld regions by up to one-third, to 0.2 pixels. Our mosaics agree with an independent registration of the same tiles by an established method to a median offset of 0.2--0.3 pixels.
\end{abstract}

\section{Introduction}
\label{sec:intro}

\begin{figure*}[!t]
  \centering
  \includegraphics[width=0.8\textwidth]{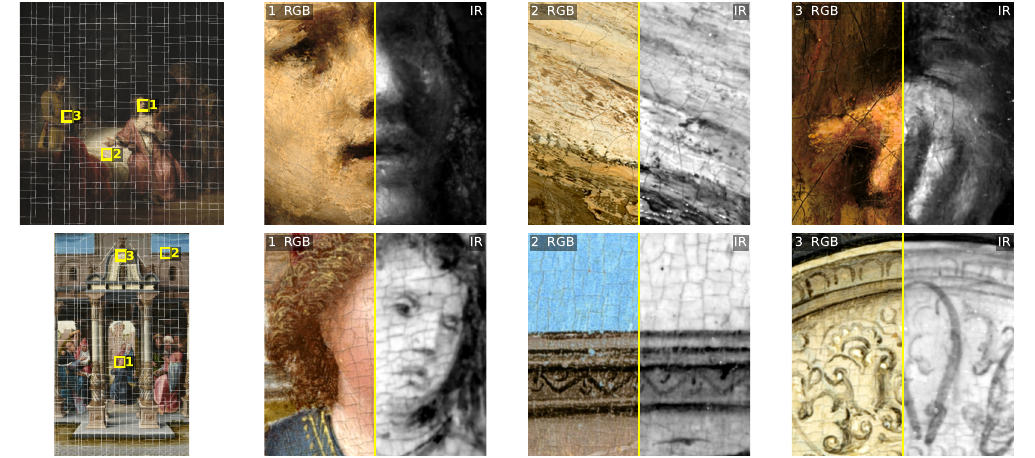}
  \caption{\textbf{Infrared tiles registered to the color image.} Top: Rembrandt van Rijn, \emph{Joseph Accused by Potiphar's Wife}, 1655, oil on canvas, courtesy National Gallery of Art, Washington. Bottom: Bernard van Orley, \emph{Christ among the Doctors}, c.~1513, oil on panel, courtesy National Gallery of Art, Washington. Left: each painting with the footprints of all automatically placed tiles and three numbered spots. Right: a split view at each spot, the color image left of the yellow line and the final registered infrared mosaic (lens calibration and global refinement) right of it; faces, folds, a hand, edges and ornament continue across the line. Display contrast stretched per crop; \cref{sec:experiments} gives the agreement over the whole painting.}
  \label{fig:teaser}
\end{figure*}

Technical imaging reveals information beneath the visible surface of paintings, including preparatory sketches, hidden details, and changes made during their creation~\cite{Conover15,Delaney16}. Conservation studies combine color (RGB) images with complementary modalities, including infrared reflectography, X-ray radiography, and reflectance and X-ray fluorescence (XRF) imaging spectroscopies. These modalities capture different physical properties and are generally not spatially aligned. Color images record visible surface reflectance, while infrared images (750--2500\,nm) can reveal structures beneath the paint surface, including preparatory sketches, due to reduced absorption and scattering in many paints (see Fig. \ref{fig:teaser}). Differences in imaging equipment and acquisition geometry produce images with distinct contrast, resolution, and spatial alignment. Moreover, the limited field of view of infrared cameras requires capturing overlapping tiles to cover an entire painting. Registering these tiles to a common reference is therefore essential for joint analysis~\cite{Conover15,Villafane23}.

 Unlike remote sensing, where features may change in contrast between modalities, they do not shift or disappear as in the case of works of art. Automating art registration presents several challenges. First, substantial cross-modal differences make it difficult to identify corresponding features between infrared and color images. Second, each infrared tile must be localized within a larger color image. Lens distortion and differences in imaging geometry further complicate alignment. Finally, there is no ground truth, that is, no independently known position of each infrared pixel in the color image. Existing solutions to this problem rely on classical signal processing, mutual-information optimization, or learned features~\cite{Conover15,Villafane23,Amiri25,Sindel21,Sindel26}, but robust, fast, fully automatic registration of large infrared tile collections remains challenging.

We introduce a fully automatic coarse-to-fine framework for registering infrared tiles to a color reference image (\cref{fig:pipeline}). Our approach first identifies the approximate location of each tile, then refines its alignment through cross-modal feature matching. Tiles that fail to register are recovered using information from successfully aligned neighboring tiles. We subsequently estimate a shared lens distortion model and jointly optimize all tile transformations using both cross-modal correspondences and overlaps between neighboring tiles. Finally, we introduce a registration validation strategy based on withheld image regions, enabling parameter selection and evaluation without ground-truth alignment.
\noindent Our main contributions are as follows.

\begin{itemize}
    \item \textbf{Cross-modal tile localization.} We show that intermediate-layer foundation-model features outperform final-layer features for locating infrared tiles in color images, enabling automatic registration without domain-specific training.

    \item \textbf{Lens distortion calibration and global refinement.} We estimate shared lens distortion without a distortion calibration target and jointly optimize tile alignment using cross-modal correspondences and tile overlaps.

    \item \textbf{Ground-truth-free evaluation.} We introduce a registration validation strategy based on withheld image regions, allowing parameter selection and evaluation without ground truth.
\end{itemize}

We evaluate the framework on three paintings comprising 397 infrared tiles. All tiles are registered automatically to sub-pixel precision, measured against the color image and against an independent registration. Lens correction reduces the median error against the color image by up to one-third, and the final mosaics agree with the independent registration to a median of 0.2--0.3\,px. We have also applied it to four other paintings, not reported here due to lack of space.

\section{Related Work}
\label{sec:related}

\paragraph{Registration of technical images of paintings.}
Cross-modal registration of technical images remains challenging and often requires manual intervention~\cite{Villafane23,Amiri25}. Conover \etal~\cite{Conover11,Conover15} developed automated registration and mosaicking of infrared tiles, X-radiographs and reflectance and XRF image cubes, applied to over 100 paintings. Their approach combines phase correlation, wavelet-based features, and normalized cross-correlation, fitting an independent polynomial transformation to each tile rather than jointly optimizing the mosaic.

Recent methods register XRF element maps to color images using mutual information. Villafa\~ne \etal~\cite{Villafane23} use coarse-to-fine optimization with similarity, affine, and B-spline transformations, requiring approximate manual initialization. Amiri and Messinger~\cite{Amiri25} automate elemental-map selection and optimize registration using mutual information, but challenging cases require user-guided preprocessing. Sindel \etal~\cite{Sindel21,Sindel26} introduce learned crack-based features for registering color, infrared, UV, and X-ray images, later extending their approach to non-rigid registration of large paintings. Their method requires annotated crack patterns for training and manually annotated control points for evaluation. Unlike these whole-image approaches, we address the registration of hundreds of initially unplaced infrared tiles, without manual initialization.

\vspace{-0.2cm}
\paragraph{Learned feature matching.}
Learned detectors and descriptors~\cite{DeTone18,Potje24}, attentional matchers~\cite{Sarlin20,Lindenberger23}, and detector-free dense matchers~\cite{Sun21loftr,Wang24eloftr} have advanced image registration beyond handcrafted features~\cite{Lowe04,Rublee11}. Recent matchers also target cross-modal registration~\cite{Ren25minima,He25matchanything}. Although previous studies report difficulties with feature-based matching across technical imaging modalities~\cite{Villafane23,Amiri25}, CraquelureNet demonstrates the potential of learned cross-modal features~\cite{Sindel21}. We show that, given approximate tile localization, an off-the-shelf dense matcher trained on ordinary photographs achieves sub-pixel agreement between infrared and color images (\cref{sec:exp_matchers}).

\paragraph{Foundation features for localization.}
Intermediate layers of self-supervised vision transformers preserve spatial information, while deeper layers increasingly capture semantic content~\cite{Caron21,Oquab23,Amir21}. Such features have been used for visual localization and place recognition~\cite{Keetha24,Taira18,Sarlin19}. Rather than retrieving images from a database, we use intermediate DINOv2 features to localize infrared tiles directly within a single color reference image, replacing manual initialization or classical phase-correlation localization~\cite{Conover15,Villafane23}.
\vspace{-0.4cm}
\paragraph{Mosaicking and joint refinement.}
Joint image alignment is well established in panorama stitching and bundle adjustment~\cite{Brown07,Triggs99}, including methods that estimate lens distortion~\cite{SawhneyKumar99,Fitzgibbon01}. However, conventional target-free calibration often relies on multiple views of three-dimensional scenes~\cite{Stamatopoulos14}, which are unavailable when imaging a flat painting. Shared distortion has also been estimated from overlapping microscopy tiles, but only with large overlaps~\cite{Kaynig10}.

In technical imaging of paintings, existing methods typically fit separate transformations to individual images, using polynomial~\cite{Conover15}, B-spline~\cite{Villafane23}, or thin-plate-spline warps~\cite{Sindel26}. Conover \etal~\cite{Conover13} also correct scan-mirror distortion in hyperspectral image cubes, fitting a separate polynomial to each cube. In contrast, we estimate one lens distortion model shared across all infrared tiles directly from cross-modal correspondences. We then jointly refine all tile transformations using both infrared-to-color matches and overlaps between neighboring tiles, avoiding the accumulation of errors from sequential registration.

\paragraph{Evaluation without ground truth.}
Evaluating multimodal registration without ground-truth correspondences is difficult, as image similarity and transformation consistency do not necessarily imply correct alignment~\cite{Li23cardiac,Twining20}. Previous studies rely on visual overlays~\cite{Villafane23,Amiri25}, specially prepared reference paintings~\cite{Conover15}, or manually annotated control points~\cite{Sindel21,Sindel26}. We instead evaluate registration using complementary measures, account for missing or failed tiles, and select parameters on withheld image regions.

\section{Methodology}
\label{sec:methodology}

\subsection{Problem Formulation}
\label{sec:method_formulation}

\begin{figure*}[t]
  \centering
  \includegraphics[width=\textwidth]{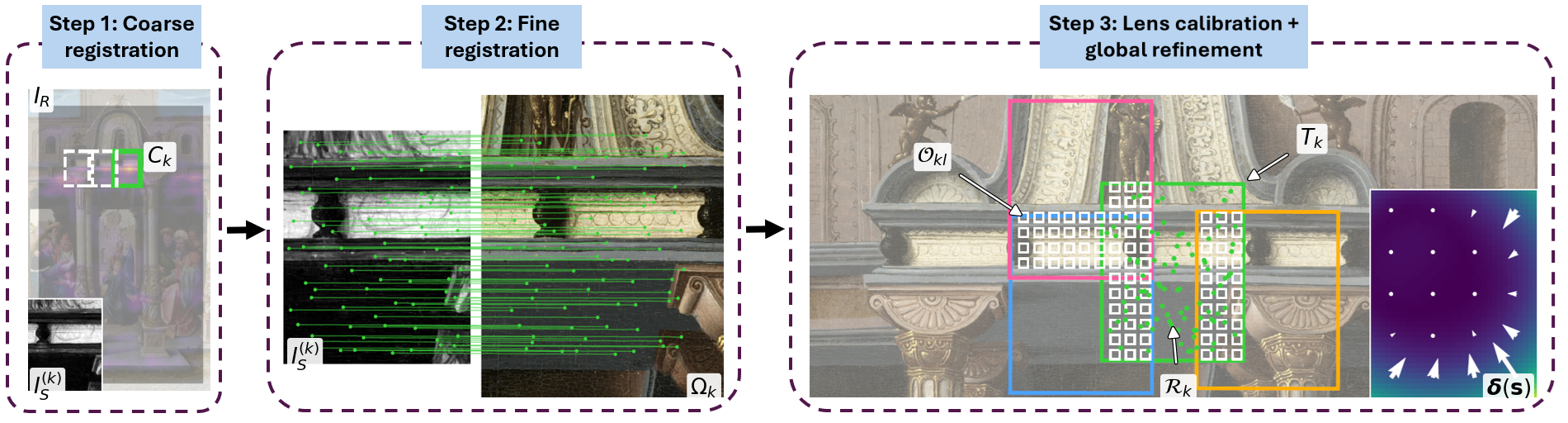}
  \caption{\textbf{Pipeline}, shown on one tile of \emph{Christ among the Doctors} (Bernard van Orley, c.~1513). (1)~The tile's intermediate DINOv2 tokens are correlated with the color image; boxes mark the three highest peaks, the first one (green) correct; inset: the tile. (2)~eLoFTR matches the tile to the color image in a window around the peak (3{,}552 inliers within 2\,px of the final affine; 80 drawn, one per $64\times64$\,px cell of the tile), and an affine is fitted; tiles that fail are recovered from placed neighbors. (3)~A lens shared by all tiles is calibrated from a dozen tiles (inset: correction magnitude over one tile, largest at the corners, which lie in the overlap region; arrows $\times80$), and all tiles are refined jointly from their matches to the color image (green dots, $\mathcal{R}_k$) and the windows in their overlaps (white squares, $\mathcal{O}_{kl}$).}
  \label{fig:pipeline}
\end{figure*}

We aim to automatically register a collection of infrared tiles to a single color image of a painting, without knowing the initial locations of the tiles. Let $I_R \in \mathbb{R}^{H_R \times W_R}$ denote the reference image, the color image in grayscale, and let $\{I_S^{(k)}\}_{k=1}^{K}$ denote the infrared tiles, each of size $h\times w$. All tiles are acquired using the same camera and lens. Our goal is to determine a transformation $T_k$ that maps each pixel coordinate $\mathbf{s}\in\mathbb{R}^2$ of tile $k$ to its corresponding position in the reference image. Since the painting is approximately planar and the tiles cover relatively small regions, we assume that each transformation is affine, while adding correction for lens distortion:
\vspace{-0.1cm}
\begin{equation}
    T_k(\mathbf{s}) =
    \mathbf{A}_k\big(\mathbf{s}+\boldsymbol{\delta}(\mathbf{s})\big)
    +\mathbf{t}_k,
    \label{eq:tile_model}
\end{equation}
where $\mathbf{A}_k\in\mathbb{R}^{2\times2}$ and
$\mathbf{t}_k\in\mathbb{R}^2$ describe the tile-specific affine transformation, and
$\boldsymbol{\delta}:\mathbb{R}^2\to\mathbb{R}^2$ is a spatially varying lens distortion correction shared across all tiles.

Registering infrared and color images is challenging since the two modalities capture different physical properties, and corresponding regions may have substantially different appearances. We address this challenge through three stages: (I) \textit{Initial tile registration:} Locate and align each infrared tile independently using cross-modal feature matching, initially ignoring lens distortion ($\boldsymbol{\delta}=0$; Secs.~\ref{sec:method_coarse}--\ref{sec:method_rescue}). (II) \textit{Lens distortion correction:}
    Estimate the shared distortion model from reliably matched tiles, correct all tiles, and repeat the initial registration (Sec.~\ref{sec:method_lens}). (III)  \textit{Global refinement:}
    Jointly refine all tile transformations using both tile-to-reference correspondences and overlaps between neighboring tiles (Sec.~\ref{sec:method_global}).
Unlike independent tile registration, our complete framework exploits the relationships between overlapping tiles to obtain a globally consistent alignment. The entire process is automatic, requiring neither manual tile placement nor painting-specific parameter tuning.
\vspace{-0.2cm}
\paragraph{Preprocessing.}
The infrared intensities are linearly stretched between their 1st and 99th percentiles, and the color image is converted to grayscale. For fine feature matching, contrast-limited adaptive histogram equalization (CLAHE)~\cite{Zuiderveld94} is applied to both modalities, using a clip limit of 3 and an $8\times8$ grid. Note that coarse localization uses the images without CLAHE.

\subsection{Coarse Localization with DINOv2}
\label{sec:method_coarse}

The first challenge is to determine where each infrared tile belongs in the reference image, despite substantial differences in appearance between the two modalities. Rather than comparing image intensities directly, we use DINOv2~\cite{Oquab23} to extract feature descriptors from both images and search for regions with similar representations.
\vspace{-0.2cm}
\paragraph{Feature extraction.}
DINOv2-Small represents each image as a spatial grid of 384-dimensional patch descriptors. As demonstrated in Sec.~\ref{sec:exp_coarse}, descriptors extracted after the 6th of its 12 transformer blocks provide more reliable cross-modal matching than those from the final layer. These intermediate descriptors are used throughout the pipeline. To obtain comparable feature resolution across images, the reference image and tiles are resized using a scaling factor, $\rho=8P/\min(h,w)$, where $P=14$ is the DINOv2 patch size. This makes the shorter side of each tile span eight descriptors, unless the factor is capped to limit the reference feature map to 12{,}000 descriptors. Grayscale images are replicated into three channels to match network input.

The resulting feature maps are spatially mean-centered and $\ell_2$-normalized:
\vspace{-0.2cm}

\begin{equation}
    \hat{F}(c,y,x) =
    \frac{F(c,y,x)-\bar{F}(c)}
    {\lVert F(\cdot,y,x)-\bar{F}(\cdot)\rVert_2},
    \label{eq:featnorm}
\end{equation}
\vspace{-0.2cm}
\noindent where $\bar{F}(c)$ is the spatial mean of channel $c$.
\vspace{-0.1cm}
\paragraph{Tile localization.}
For each tile, we compare its normalized feature map $\hat F_S^{(k)}$ with the reference feature map $\hat F_R$ at every possible position. This produces a similarity map:
\vspace{-0.2cm}
\begin{equation}
    C_k(p,q) =
    \frac{1}{h_Sw_S}
    \sum_{c,i,j}
    \hat{F}_R(c,q+i,p+j)
    \hat{F}_S^{(k)}(c,i,j),
    \label{eq:simmap}
\end{equation}
where $(p,q)$ denotes a location in the reference feature map and $h_S\times w_S$ is the spatial size of the tile feature map.

High similarity indicates a potential location of the tile. For tiles with multiple spectral bands, we average the similarity maps across bands. We retain the three highest peaks, using non-maximum suppression with a radius of half the tile size, as candidates for subsequent fine matching. The block and feature resolution were chosen by a sweep of DINOv2 alone, without fine matching (Sec.~\ref{sec:exp_coarse}).

\subsection{Fine Alignment}
\label{sec:method_fine}

The coarse localization stage provides candidate locations for each infrared tile. Next, these candidates are refined by matching image features between the tile and the corresponding region of the reference image. For fine alignment, the three candidates are examined in decreasing order of similarity. For each candidate, a region $\Omega_k$ is cropped from $I_R$, corresponding to the predicted tile location with an additional 15\% margin on each side. The pretrained eLoFTR matcher~\cite{Wang24eloftr} is then used without modification to establish correspondences between the infrared tile and the cropped reference region. For tiles with multiple spectral bands, correspondences from all bands are combined.

Next, an affine transformation $\mathbf{M}_{\mathrm{loc}}$ is estimated from the correspondences $\mathcal{C}_k$ using RANSAC~\cite{Fischler81}, with an inlier threshold of $\tau=2$\,px. A candidate is accepted if at least $N_{\min}=30$ inliers are found, a threshold set empirically by inspecting the registration quality of noisy tiles. We retain the first candidate satisfying this condition. Since matching is performed within a cropped region, the estimated transformation is converted to reference-image coordinates by
\begin{equation}
    \mathbf{M}_k =
    \mathbf{W}_\Omega\,\mathbf{M}_{\mathrm{loc}},
    \label{eq:lift}
\end{equation}
where $\mathbf{W}_\Omega$ translates the crop's top-left corner $(x_\Omega,y_\Omega)$ to the reference image. At this stage, each tile is aligned independently.

\subsection{Neighbor-Guided Tile Recovery}
\label{sec:method_rescue}

Some tiles fail at all three candidate locations, the three highest peaks of the similarity map $C_k$ (Sec.~\ref{sec:method_coarse}; boxes in \cref{fig:pipeline}), typically because they contain large, nearly uniform regions with insufficient features for cross-modal matching. To recover these tiles, information from already registered neighboring tiles is used. Neighbors are identified from the acquisition layout, either a capture grid or an image-ID sequence. Importantly, this information is used only to recover unmatched tiles, while the initial coarse localization requires no prior knowledge of tile positions. A neighbor-prioritized recovery approach processes unmatched tiles according to the number of registered neighbors, applying four strategies sequentially: (i) Position-guided matching: For grid acquisitions, the predicted tile location is used to search a region with 25\% padding. (ii) Guided coarse localization: The similarity map $C_k$ is weighted by a Gaussian centered at the predicted position, with a width of one tile, and the three highest peaks are examined. (iii) Neighbor-based registration: The tile is matched directly to a registered neighbor $a$, giving an affine $\mathbf{M}_{a\leftarrow k}$ from tile $k$ into tile $a$; the tile is then placed by $\mathbf{M}_k=\mathbf{M}_a\mathbf{M}_{a\leftarrow k}$. (iv) Joint correspondence fitting: An affine transformation is estimated using infrared correspondences with up to four registered neighbors, together with available infrared-to-color matches.

When the acquisition grid is known, all strategies except transformation chaining restrict deviations from the predicted position to a quarter or half of a tile. If registration fails, the fallback procedure is repeated with a lower threshold of 15 inliers. Spatial constraints scale with tile dimensions, allowing consistent settings across sensors.

\subsection{Lens Calibration}
\label{sec:method_lens}

The preceding stages register infrared tiles using image correspondences and, when needed, neighboring tiles. However, all tiles are acquired using the same camera and lens, introducing a shared distortion that cannot be fully captured by individual affine transformations. This distortion is typically stronger near tile boundaries and can cause systematic registration errors, as also observed by Sindel \etal~\cite{Sindel26}. We exploit this shared structure to estimate the lens distortion directly from the tile-to-reference correspondences, without requiring a separate calibration target.

\vspace{-0.3cm}
\paragraph{Lens model.}
We model the shared lens distortion using a polynomial $\boldsymbol{\delta}(\mathbf{s})=\mathbf{D}^{\top}\boldsymbol{\phi}(\mathbf{s})$, where $\mathbf{s}=(u,v)^\top$ denotes tile coordinates centered and scaled by 300\,px, $\boldsymbol{\phi}$ contains the polynomial terms, and $\mathbf D$ their coefficients. In our case, the cubic model has 14 coefficients shared across all tiles, excluding constant and linear terms captured by the individual affine transformations. It can also account for systematic nonlinear effects, such as a slight tilt of the painting relative to the camera, when consistent across acquisitions.

To simplify the global refinement in Eq. \ref{eq:tile_model}, we approximate the distortion term by replacing $\mathbf A_k$ with a fixed matrix $\mathbf A_0$, defined as the element-wise median of the tile-specific affine matrices:
\begin{equation}
T_k(\mathbf{s}) =
\mathbf{A}_k\mathbf{s}+\mathbf{t}_k+
\mathbf{A}_0\mathbf{D}^{\top}\boldsymbol{\phi}(\mathbf{s}).
\label{eq:T_k_2}
\end{equation}
This approximation makes the transformation linear in the unknown parameters, enabling efficient joint optimization.
\vspace{-0.2cm}
\paragraph{Calibration from reliable tiles.}
We select 12 tiles with the widest spatial distribution of infrared-to-color correspondences, breaking ties by the total number of matches. The shared lens distortion and tile-specific affine transformations, $\mathbf{A}_k\mathbf{D}^{\top}\boldsymbol{\phi}(\mathbf{s})$,  are estimated jointly by alternating between their parameters, using Huber weighting~\cite{Huber64} for robustness. The resulting distortion correction is applied to all tiles, followed by a repetition of the initial registration procedure. A separate distortion model is estimated for each painting, because its perspective part depends on how the painting faced the camera (\cref{sec:exp_lens}).

\subsection{Global Refinement}
\label{sec:method_global}
Although the preceding stages accurately align individual tiles to the color image, they do not fully exploit overlaps between neighboring infrared tiles, which may lead to residual misalignments at their boundaries. To improve global consistency, we jointly refine all tile transformations using both infrared-to-color correspondences and infrared-to-infrared overlaps. Starting from the calibrated and registered tiles, we minimize a robust least-squares objective over all affine transformations $\{\mathbf{A}_k,\mathbf{t}_k\}$, optionally including a residual polynomial distortion of degree $n$ beyond the initial lens calibration ($n=0$: no additional correction).

The global refinement combines three objectives. Let $\rho_H$ denote the Huber loss~\cite{Huber64}, applied componentwise. Let \(\mathcal R_k\) denote the set of infrared-to-color point correspondences for tile \(k\), where each pair \((\mathbf s,\mathbf d)\) contains the coordinates of matching points in the infrared tile, $\mathbf s$, and reference image $\mathbf d$, respectively, obtained during fine matching. First, each infrared tile is aligned with the color image using the correspondences $\mathcal{R}_k$ :
\vspace{-0.2cm}
\begin{equation}
E_{\text{rgb}}=\sum_k\sum_{(\mathbf{s},\mathbf{d})\in\mathcal{R}_k}
\rho_H\!\left(\frac{T_k(\mathbf{s})-\mathbf{d}}{\sigma_{\text{rgb}}}\right).
\end{equation}
Second, consistency between overlapping infrared tiles is enforced using correspondences $\mathcal{O}_{kl}$:
\vspace{-0.1cm}
\begin{equation}
E_{\text{ir}}=\sum_{(k,l)}\sum_{(\mathbf{p},\mathbf{q})\in\mathcal{O}_{kl}}
\rho_H\!\left(\frac{T_k(\mathbf{p})-T_l(\mathbf{q})}{\sigma_{\text{ir}}}\right).
\end{equation}
Finally, weak regularization prevents excessive deformation of tiles with sparse correspondences by keeping their affine transformations close to the median matrix $\mathbf{A}_0$ (in Eq. \ref{eq:T_k_2}):
\vspace{-0.2cm}
\begin{equation}
E_{\text{shape}}=\sum_k
\rho_H\!\left(\frac{\mathbf{A}_k-\mathbf{A}_0}{\sigma_{\text{lin}}}\right).
\end{equation}
Here, $\sigma_{\text{rgb}}$, $\sigma_{\text{ir}}$, and $\sigma_{\text{lin}}$ control the relative contributions of the terms. The final transformations are obtained by jointly minimizing: $\min_{\{\mathbf{A}_k,\mathbf{t}_k\},\,\mathbf D}
\quad E_{\text{rgb}}+E_{\text{ir}}+E_{\text{shape}}.
$
The residual distortion coefficients $\mathbf D$ are included only when an additional polynomial correction of degree $n$ is enabled ($n=0$ indicates no correction).

For infrared-to-color matching, correspondences within 8\,px of the current alignment are selected, distributed across $64\times64$\,px cells, with at most 1000 matches per tile. Infrared-to-infrared correspondences are extracted from overlapping regions using normalized cross-correlation of $32\times32$\,px windows, with a $\pm6$\,px search and sub-pixel refinement of peaks above 0.5.

The objective is minimized using iteratively reweighted least squares, with eight reweighting steps solved by sparse LSQR~\cite{Paige82}, repeated over three outer iterations that update the correspondences and distortion correction. In our experiments we set $\sigma_{\text{lin}}=0.02$, while $\sigma_{\text{rgb}}$, $\sigma_{\text{ir}}$, and $n$ are selected without ground-truth alignment (Sec.~\ref{sec:method_selection}). The same framework estimates lens distortion directly from uncorrected tiles using a cubic polynomial (\cref{sec:exp_lens}).

To construct the final mosaic, the undistorted tiles are aligned using their affine transformations $(\mathbf{A}_k,\mathbf{t}_k)$ and blended using distance-transform feathering. After removing a 2\,px border, each tile is weighted by its distance from the nearest invalid pixel, with weights normalized to $[0,1]$. This produces smooth transitions between overlapping tiles, although fine details within overlaps may be softened.

\subsection{Evaluation without Ground Truth}
\label{sec:eval_metrics}
Evaluating cross-modal registration is challenging because no ground-truth correspondences or manually annotated control points are available for these paintings. Moreover, even perfectly aligned infrared and color images may differ in their appearance and edge locations, making direct pixel comparisons unreliable. We therefore evaluate registration through several complementary measures of \emph{agreement} with the color image and with an independent registration of the same infrared tiles (Sec.~\ref{sec:exp_conover}), rather than absolute accuracy. Due to appearance differences, these measures cannot be expected to reach zero and depend on the painting itself.
\vspace{-0.3cm}
\paragraph{Window metric.}
To assess local alignment, the mosaic is divided into $16\times16$\,px windows, each compared with the corresponding region of the red channel of the color image using normalized cross-correlation. The resulting horizontal and vertical shifts indicate misalignment. Prior to evaluation, the best global affine transformation between the mosaic and color image is removed, allowing the metric to focus on errors. Only windows with correlation peaks above 0.4 are retained, 55--69\% of all windows depending on the painting; smooth regions give no reliable peak. Their displacement magnitudes are summarized by the median, 90th percentile (p90), and percentage within 1\,px. However, this selection favors easily matched regions and may differ between methods, potentially biasing comparisons. To address this, the matcher comparison (\cref{tab:matchers}) scores all methods on one \emph{fixed} window set per painting. Windows that cannot be evaluated, for example because of missing tiles or gaps in the mosaic, are assigned a 4\,px error. The same window correlation also compares two infrared mosaics directly (Sec.~\ref{sec:exp_conover}).

\subsection{Self-Supervised Parameter Selection}
\label{sec:method_selection}

The global refinement has three free parameters: $\sigma_{\text{rgb}}$, $\sigma_{\text{ir}}$, and $n$. To avoid bias, these parameters are selected using infrared-to-color correspondences excluded from the optimization.  We divide the reference image into a checkerboard of $256$\,px squares. In two alternating runs, correspondences from one set of squares are withheld, so half of every tile's area is withheld in each run, and registration is evaluated using the window metric only within those regions. Combining both runs ensures that every evaluated region was excluded from its corresponding optimization. Only infrared-to-color matches are withheld; the infrared-to-infrared overlap terms contain no information from the color image and are kept in every run.

We test $\sigma_{\text{rgb}}\in\{0.5,1,1.5\}$, $\sigma_{\text{ir}}\in\{0.25,1\}$, and $n\in\{0,3\}$. For each painting, we minimize the held-out p90 error, preferring the simpler lens model within 2\% of the minimum. After calibration, all three paintings select $n=0$, requiring no further distortion correction. Without calibration (\cref{tab:global}), parameters are selected on uncorrected tiles with $n=0$.

\section{Experiments}
\label{sec:experiments}

We evaluate our method on three paintings, focusing on automatic tile registration, component selection, and the effects of global refinement and lens calibration. We then compare the resulting mosaics with an independent registration method. Since ground-truth transformations are unavailable, we evaluate alignment using the complementary measures described in Sec.~\ref{sec:eval_metrics}.

\subsection{Data and Implementation}
\label{sec:exp_setup}

Our dataset consists of three paintings, each with infrared tiles and a single color reference image:
(1) \textit{The Lacemaker} (Anonymous Artist, c. 1925; courtesy National Gallery of Art, Washington; hereafter \textit{Lacemaker}): 99 tiles in three near-infrared bands (J, H, K);
(2) \textit{Christ among the Doctors} (Bernard van Orley, c. 1513; hereafter \textit{Christ}): 148 tiles in the H band (1500--1800\,nm)~\cite{Conover11};
(3) \textit{Joseph Accused by Potiphar's Wife} (Rembrandt van Rijn, 1655; hereafter \textit{Joseph}): 150 tiles in the J band.

All tiles have a resolution of $512\times640$\,px, with median overlap between neighboring tiles ranging from 19\% to 36\%. The color reference images range from $3480\times5730$ to $5699\times6146$\,px. For \textit{Lacemaker}, J is registered directly to the color image, while H and K follow through the camera's band registration. Calibration-target and frame-only captures are excluded. The color and infrared pixel scales are nearly identical, so the reference images require only cropping or padding.
\vspace{-0.3cm}
\paragraph{Implementation details.}
We apply the same pipeline to all three paintings, without painting-specific modifications. The DINO block, the matcher and the refinement were designed on \textit{Christ}, so \textit{Lacemaker} and \textit{Joseph} are held out from every design choice. Unless stated otherwise, evaluation uses feathered mosaics against the red channel of the color image (Sec.~\ref{sec:eval_metrics}). Experiments run on a consumer laptop CPU (Intel Core i7-13620H, 16\,GB RAM, no GPU) using PyTorch 2.5 and OpenCV 4.12. Reported runtimes include model loading and processing of all tiles.
\vspace{-0.1cm}
\subsection{Automatic Registration}
\label{sec:exp_simple}

We first evaluate the initial registration pipeline, consisting of coarse localization, fine matching, and failed-tile recovery, before global refinement or lens calibration. As shown in \cref{tab:simple}, the method successfully registers all 397 tiles across the three paintings, without manual initialization. This includes all nine tiles in the outermost column of \textit{Lacemaker}, despite only 24--31\% of their footprints overlapping the color image. Thus, the first localization step correctly places most tiles in \textit{Lacemaker} and \textit{Christ}. The lower localization accuracy (only about half) for \textit{Joseph} is primarily due to large regions of nearly uniform dark background, which provide few distinctive features for matching.

Examining three candidates and recovering failed tiles through neighboring registrations allows the pipeline to place every tile. Median runtime per tile: 3.7 / 3.4 / 6.0\,s; total runtime, including recovery: 17 / 12 / 34\,min. For \textit{Lacemaker}, the H and K bands are registered through J, with median / p90 / trend errors of .36 / 1.05 / .31 and .40 / 1.19 / .38\,px, respectively.  Complete registration takes 12--34 minutes per painting on a CPU.

\begin{table}[t]
\centering\small\setlength{\tabcolsep}{3pt}
\resizebox{\linewidth}{!}{%
\begin{tabular}{lccc}
\toprule
Painting & Placed & 1st peak / top 3 & Med / p90 / trend (px) \\
\midrule
Lacemaker (J) & 99/99 & 73 / 82 & .30 / .85 / .30 \\
Christ & 148/148 & 135 / 139 & .63 / 2.43 / .40 \\
Joseph & 150/150 & 74 / 89 & .39 / 1.44 / .54 \\
\bottomrule
\end{tabular}
}
\caption{\textbf{Initial tile registration} (DINO + eLoFTR + per-tile affine alignment + unmatched-tile recovery), evaluated against the color image. \emph{1st peak / top 3}: tiles registered using the first DINO candidate or one of the top three; remaining tiles are recovered using neighboring registrations. \emph{Trend}: median across tiles of the maximum corner displacement predicted by an affine fit to the window shifts.}
\label{tab:simple}
\end{table}

\subsection{Localization and Matching Methods}
\label{sec:exp_components}
We evaluate the two main components of our registration pipeline: coarse localization and fine matching. By comparing alternative methods while keeping the remaining pipeline fixed, we assess their contributions to registration accuracy and justify our final choices.
\vspace{-0.2cm}
\paragraph{Coarse localization.}
\label{sec:exp_coarse}

We evaluate DINOv2 for coarse localization, matching each infrared tile against the color image. We vary the feature extraction layer (blocks 4--12) and spatial resolution (4--16 feature cells per tile short side), without fine matching. We measure top-1 accuracy as the percentage of tiles whose highest-scoring candidate lies within 0.3 tile widths of the final position.

At eight feature cells, intermediate block 6 substantially outperforms the final block (12), achieving top-1 accuracies of 74\% versus 38\% on \textit{Lacemaker}, 91\% versus 82\% on \textit{Christ}, and 49\% versus 31\% on \textit{Joseph}. Block 4 performs slightly better on \textit{Lacemaker} and \textit{Joseph}, but worse on \textit{Christ}. We therefore select block 6 with eight feature cells, a configuration fixed on \textit{Christ}. Tiles not localized by the first candidate are subsequently handled through candidate verification and failed-tile recovery.

We also compare DINOv2 with phase correlation~\cite{Conover15}, gradient-based correlation, mutual information, and NetVLAD~\cite{Arandjelovic16}. DINOv2 places the most tiles directly on \textit{Christ} (139 versus 100--133) and is substantially faster than NetVLAD (12 versus 59 minutes), while phase correlation retrieves better on \textit{Lacemaker} and \textit{Joseph}. Detailed comparisons are given in \cref{sec:supp_retrieval}.

\begin{table}[b]
\centering\footnotesize\setlength{\tabcolsep}{2.5pt}
\begin{tabular}{@{}lrrrrrr@{}}
\toprule
& \multicolumn{3}{c}{Lacemaker} & \multicolumn{3}{c}{Christ} \\
\cmidrule(lr){2-4}\cmidrule(l){5-7}
Matcher & Tiles & Med. & $\le$1\,px & Tiles & Med. & $\le$1\,px \\
\midrule
eLoFTR~\cite{Wang24eloftr} & 99 & \textbf{.32} & \textbf{88\%} & 148 & \textbf{.82} & \textbf{56\%} \\
RoMa~\cite{Edstedt24roma} & 75 & .34 & 76\% & 130 & .86 & 55\% \\
EDM~\cite{Li25edm} & 99 & .40 & 81\% & 148 & .83 & \textbf{56\%} \\
SP+LightGlue~\cite{DeTone18,Lindenberger23} & 99 & .42 & 83\% & 148 & 1.19 & 43\% \\
SP+SuperGlue~\cite{DeTone18,Sarlin20} & 99 & .45 & 80\% & 148 & 1.09 & 46\% \\
MINIMA~\cite{Ren25minima} & 99 & .66 & 67\% & 148 & 1.18 & 43\% \\
XFeat+LighterGlue~\cite{Potje24} & 99 & .68 & 65\% & 148 & 1.25 & 41\% \\
MatchAnything~\cite{He25matchanything} & 98 & .80 & 59\% & 147 & 1.10 & 47\% \\
SIFT+LightGlue~\cite{Lowe04,Lindenberger23} & 94 & 1.12 & 46\% & 148 & 1.09 & 47\% \\
SIFT+NN~\cite{Lowe04} & 76 & 4.00 & 14\% & 135 & 2.94 & 21\% \\
\bottomrule
\end{tabular}
\caption{\textbf{Fine matcher comparison}, with all other pipeline components fixed. \emph{Tiles}: correctly registered tiles (out of 99/148), excluding scale errors above 10\% or center deviations above 20\,px from the consensus. \emph{Med.}: fixed-window median alignment error (px); \emph{$\le$1\,px}: percentage of windows with error at most 1\,px. Both use the same evaluation windows on the color image (Sec.~\ref{sec:eval_metrics}).}
\label{tab:matchers}
\end{table}
\paragraph{Fine matching.}
\label{sec:exp_matchers}

We next compare fine matchers while keeping the remaining pipeline fixed (\cref{tab:matchers}). eLoFTR achieves the lowest median alignment error on both \textit{Lacemaker} and \textit{Christ}, registering every tile. EDM performs comparably on \textit{Christ}, while modality-agnostic matchers such as MINIMA~\cite{Ren25minima} and MatchAnything~\cite{He25matchanything} generally produce larger errors. Sparse matchers also perform less accurately, and SIFT-based methods fail to place several tiles. These results show that, once the approximate tile location is known, a general-purpose dense matcher can achieve sub-pixel cross-modal alignment without specialized training. On \textit{Joseph}, held out from this choice, eLoFTR and EDM again lead (\cref{sec:supp_matchers}).

\subsection{Global Refinement and Lens Calibration}
\label{sec:exp_global}

We evaluate three configurations: initial registration, global refinement without lens calibration, and global refinement after lens calibration (\cref{tab:global}). Because infrared-to-color correspondences are used during optimization, we evaluate refinement on image regions held out from the optimization (Sec.~\ref{sec:method_selection}).

Global refinement without lens calibration improves the held-out 90th-percentile error on all three paintings, although its effect on the median varies. Adding lens calibration consistently improves both measures, achieving held-out median errors of 0.20, 0.61, and 0.27\,px on \textit{Lacemaker}, \textit{Christ}, and \textit{Joseph}, respectively (see Fig. \ref{fig:teaser}). The relative contributions differ across paintings. Lens calibration provides the largest improvement on \textit{Lacemaker}, while global refinement is particularly effective on \textit{Joseph}. For \textit{Christ} the gain is smaller, but the full pipeline is still best.

\begin{table}[b]
\centering\small\setlength{\tabcolsep}{3pt}
\resizebox{\linewidth}{!}{%
\begin{tabular}{lcccccc}
\toprule
 & \multicolumn{2}{c}{Lacemaker} & \multicolumn{2}{c}{Christ} & \multicolumn{2}{c}{Joseph} \\
\cmidrule(lr){2-3}\cmidrule(lr){4-5}\cmidrule(lr){6-7}
 & held-out & all & held-out & all & held-out & all \\
\midrule
Initial registration & -- & .303 / .85 & -- & .634 / 2.43 & -- & .393 / 1.44 \\
Global refinement & .305 / .75 & .271 / .68 & .672 / 2.33 & .674 / 2.33 & .321 / 1.01 & .295 / .95 \\
Lens cal.\ + global refinement &\textbf{.202 / .57} & \textbf{.197 / .56} & \textbf{.607 / 2.32} & \textbf{.594 / 2.30} & \textbf{.270 / .89} & \textbf{.263 / .88} \\
\bottomrule
\end{tabular}
}
\caption{\textbf{Global refinement}: window-metric median / p90 (px) against the red channel of the color image. \emph{Held-out}: windows in checkerboard squares whose infrared-to-color matches the refinement did not see. \emph{All}: every window, which is not independent of the refinement. Without a refinement there is no held-out split (--). \emph{Lens calibration}: tiles undistorted with the 12-tile calibration (\cref{sec:exp_lens}) before matching.}
\label{tab:global}
\end{table}

\vspace{-0.3cm}
\paragraph{Lens calibration.}
\label{sec:exp_lens}

We estimate a shared lens distortion model from 12 tiles with spatially distributed cross-modal correspondences. The resulting correction closely matches a model estimated jointly during global refinement, with RMS differences of 0.06, 0.11, and 0.08\,px for \textit{Lacemaker}, \textit{Christ}, and \textit{Joseph}, respectively. Correcting the tiles before refinement achieves comparable results to jointly estimating the lens model. Lenses from 4--24 or random tiles match it within .03\,px on held-out squares, and it helps as much on tiles outside the calibration set (\cref{sec:supp_lens,sec:supp_calib}).
To examine the recovered distortion, we compare its radial component with an independent grid calibration of the same camera. On two of the three paintings, \textit{Lacemaker} and \textit{Joseph}, the estimated radial coefficient matches the grid calibration (within 2\% and 6\%), while on \textit{Christ} it is about 20\% lower. The recovered correction also contains a perspective component consistent with a slight tilt of the painting relative to the camera.
\subsection{Comparison with Independent Registration}
\label{sec:exp_conover}

\begin{table}[t]
\centering\small\setlength{\tabcolsep}{3pt}
\resizebox{\linewidth}{!}{%
\begin{tabular}{lccc}
\toprule
Painting & Initial registration & Global refinement & Lens cal.\ + global refinement \\
\midrule
Lacemaker (H) & .28 / .95 & .22 / .61 & \textbf{.21 / .60} \\
Christ & .34 / 2.21 & \textbf{.28} / 1.33 & .32 / \textbf{1.22} \\
Joseph & .36 / 1.97 & \textbf{.25 / .82} & .31 / .85 \\
\bottomrule
\end{tabular}
}
\caption{\textbf{Agreement with Conover \etal}~\cite{Conover15}: our mosaics against the reference mosaic, median / 95th percentile (px), $16\times16$\,px windows. With no ground truth available, this independent, established registration is our closest reference for accuracy.}
\label{tab:conover}
\end{table}

Finally, we compare our mosaics with independently generated mosaics using the established method of Conover \etal~\cite{Conover15} (\cref{tab:conover}). The comparison uses the H band for \textit{Lacemaker} and \textit{Christ}, and the J band for \textit{Joseph}. Unlike our approach, their method registers tiles independently using phase correlation and polynomial warping.

With all parameters fixed, we measure agreement between the mosaics using $16\times16$\,px window cross-correlation, independently of the color image. Global refinement reduces the 95th-percentile disagreement by 36--58\% across the three paintings. Lens calibration further reduces large differences for \textit{Christ}, but has little effect on \textit{Lacemaker} and slightly increases the median disagreement for \textit{Christ} and \textit{Joseph}. The reference mosaic does not use the tile overlaps, where lens distortion is largest, so this comparison cannot show the lens gain; against the color image, the lens lowers our \textit{Lacemaker} median from .26 to .18\,px (\cref{tab:lace_rgb}).

We additionally compare both methods against the color image for \textit{Lacemaker} (\cref{tab:lace_rgb}), where reliable cross-modal matches are available across most of the painting. With lens calibration, our mosaic achieves a median error of 0.18\,px, compared with 0.19\,px for the independent registration.

Without ground truth, agreement between independently generated mosaics indicates consistency rather than absolute accuracy. Disagreement may reflect errors in either method, including improvements over the existing registration. We therefore interpret this comparison alongside the evaluation against the color image, not as ground truth.

\begin{table}[b]
\centering\small\setlength{\tabcolsep}{4pt}
\begin{tabular}{lccc}
\toprule
Lacemaker, against the color image & Windows & Median & p95 \\
\midrule
Conover \etal~\cite{Conover15} & 90\% & .19 & .50 \\
Ours, initial registration & 84\% & .30 & .86 \\
Ours, global refinement & 84\% & .26 & .62 \\
Ours, lens cal.\ + global refinement & 84\% & \textbf{.18} & \textbf{.48} \\
\bottomrule
\end{tabular}
\caption{\textbf{Against the color image}, Lacemaker: each mosaic against the red channel of the color image, $32\times32$\,px windows with specular pixels removed (px). \emph{Windows}: share with a usable peak.}
\label{tab:lace_rgb}
\end{table}

\section{Discussion and Conclusion}
\label{sec:conclusion}

One frozen configuration registers the tile sets of three paintings, and a shared lens calibrated from a dozen tiles removes the error that grows toward tile corners. The gain holds on withheld regions of the color image. Against an independent registration of the same infrared tiles, the full pipeline lowers the 95th percentile of the disagreement by one-third to more than one-half relative to the per-tile result. Both checks measure agreement, not accuracy. The DINO block, the matcher and the refinement were designed on Christ; on Lacemaker and Joseph the matcher and refinement choices hold and intermediate DINO blocks again outperform the final one (\cref{sec:exp_coarse,sec:supp_matchers}); only the free parameters were chosen on withheld data. So far the same pipeline has placed all 558 tiles of seven paintings, including single-band, multiband and hyperspectral reflectance (RIS) infrared captures; three are evaluated here. Future work: expert landmarks to measure accuracy directly, better placement of the corner tiles, more paintings, use by other groups, and other imaging modalities.

\section*{Acknowledgments}
The research reported in this article was supported by the Humanities and AI Virtual Institute (HAVI), a program of Schmidt Sciences under grant number G-25-70108.
We thank the National Gallery of Art, Washington, for providing the images and the reference mosaics produced with the method of Conover \etal~\cite{Conover15}.
We also wish to express our sincere thanks to Dr.~Erich Uffelman for his expert advice and valuable discussions of this study, and to Dr.~Kate Dooley.
A large language model (Claude, Anthropic) was used to help draft and edit the text and to write analysis, evaluation and figure scripts; the authors checked all content and take full responsibility for it.

\paragraph{Image credits.}
\textit{The Lacemaker}, Anonymous Artist, c.~1925; \textit{Christ among the Doctors}, Bernard van Orley, c.~1513; \textit{Joseph Accused by Potiphar's Wife}, Rembrandt van Rijn, 1655. Images courtesy National Gallery of Art, Washington.

{
    \small
    \bibliographystyle{ieeenat_fullname}
    \bibliography{main}
}

\clearpage
\appendix
\twocolumn[
  \centering
  \Large
  \textbf{Appendix}\\
  \vspace{1.0em}
]

We use the short names of the main text: \textit{Lacemaker} (\textit{The Lacemaker}, Anonymous Artist, c.~1925, oil on canvas), \textit{Christ} (\textit{Christ among the Doctors}, Bernard van Orley, c.~1513, oil on panel) and \textit{Joseph} (\textit{Joseph Accused by Potiphar's Wife}, Rembrandt van Rijn, 1655, oil on canvas).

\section{Robustness of the Lens Distortion Calibration}
\label{sec:supp_lens}

We test whether the result depends on which tiles calibrate the lens, and on the form of the lens model. \Cref{tab:lens_robust} gives the window error of the final mosaic against the color image (the $16\times16$\,px window metric of \cref{sec:eval_metrics}), as median / 90th percentile on held-out squares (\cref{sec:method_selection}) for lenses calibrated from 4 to 24 tiles: all land within .03\,px of the 12-tile result, while dropping the lens correction costs .08--.12\,px. Three lenses, each calibrated from 12 tiles drawn at random from all tiles with at least 100 matches, give .610--.640\,px on \textit{Christ} and .204--.205\,px on \textit{Lacemaker}, against .616 and .202\,px for our 12-tile lens. Each lens is held fixed and the refinement is solved on the same matches, so the numbers differ slightly from \cref{tab:global}.

For the form of the model, a standard Brown--Conrady lens~\cite{Conrady19,Brown71} (radial terms $k_1 r^2 + k_2 r^4$ and tangential terms $p_1, p_2$, fitted to the same matches) does as well as our cubic polynomial. Keeping only the radial part of our lens ($k_1 r^2$) or only its tilt part (the first-order perspective of a tilted plane) is worse; the two together, three coefficients, are as good as the full lens. This is the split we compare with the lab calibration in \cref{sec:supp_grid}.

\begin{table}[h]
\centering\small\setlength{\tabcolsep}{4pt}
\begin{tabular}{lcc}
\toprule
lens & Christ & Lacemaker \\
\midrule
no correction & .700 / 2.32 & .320 / .80 \\
4 tiles & .617 / 2.32 & .205 / .59 \\
8 tiles & .634 / 2.31 & .203 / .58 \\
12 tiles & .616 / 2.30 & .202 / .58 \\
24 tiles & .644 / 2.30 & .202 / .58 \\
\midrule
Brown--Conrady & .603 / 2.31 & .209 / .60 \\
radial only & .651 / 2.29 & .241 / .67 \\
tilt (perspective) only & .660 / 2.33 & .296 / .72 \\
radial + tilt (3 coeff.) & .609 / 2.32 & .201 / .58 \\
\bottomrule
\end{tabular}
\caption{\textbf{Lens distortion calibration robustness}: window error of the mosaic against the color image, median / 90th percentile (px), on held-out squares. Held-out: checkerboard squares whose infrared-to-color matches the refinement did not see, both halves of the checkerboard pooled. Top: lenses calibrated from the $k$ tiles with the best-spread matches. Bottom: other forms of the 12-tile lens.}
\label{tab:lens_robust}
\end{table}

\section{Lens Distortion Calibration from 12 Tiles}
\label{sec:supp_calib}
We test whether a lens calibrated on 12 tiles carries over to the other tiles. \Cref{tab:calib} applies it, and the lens estimated inside the global refinement, to the tiles not used for calibration, each lens on its own. Here the measure is not the window error of \cref{tab:lens_robust} but the residual of the individual infrared-to-color matches after one robust affine per tile, with the lens fixed: their median, and the share within 2\,px over the whole tile and in its corners, where lens distortion is largest. Single matches carry the matcher's own point noise, so these values are higher than window errors; what matters is the difference between rows. The 12-tile lens does as well as the jointly estimated one.

\begin{table}[t]
\centering\small\setlength{\tabcolsep}{3pt}
\resizebox{\linewidth}{!}{%
\begin{tabular}{lcc}
\toprule
lens & Christ & Lacemaker \\
\midrule
no lens & .702 / 91.4 / 89.2 & .645 / 93.9 / 91.3 \\
12-tile lens & .667 / 91.7 / 90.9 & \textbf{.600} / \textbf{94.3} / \textbf{94.1} \\
lens from the global refinement & \textbf{.664} / \textbf{91.7} / \textbf{91.0} & .602 / \textbf{94.3} / 94.0 \\
\bottomrule
\end{tabular}
}
\caption{\textbf{Lens distortion calibration from 12 tiles}, tested on the tiles outside the calibration set: residual of the individual matches against the color image, median (px) / share within 2\,px (\%) / share within 2\,px in the tile corners (\%).}
\label{tab:calib}
\end{table}

\section{Calibrated Lens and the Lab Calibration}
\label{sec:supp_grid}
\begin{figure}[t]
  \centering
  \includegraphics[width=.85\linewidth]{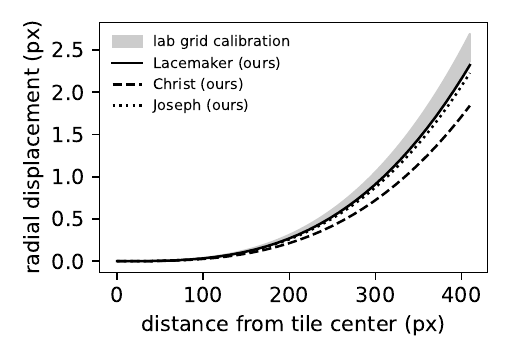}
  \caption{\textbf{Radial distortion}, lab grid calibration (gray band: 25 to 35\,cm working distance) against the radial part of our lens on each painting, over the tile out to its corners.}
  \label{fig:grid}
\end{figure}

We compare the lens recovered from the paintings with a lab calibration of the same camera. An independent grid calibration of the infrared camera, at working distances of 25 and 35\,cm, gives a radial coefficient $k_1 = 3.44$ and $3.91\times10^{-8}$\,px$^{-2}$ (fit scatter .08--.09\,px). Our lens also contains the tilt of each painting relative to the camera, which the grid does not share. We therefore separate our 12-tile lens, by a least-squares fit over the tile, into a radial part ($k_1 r^2$), a tilt part, and a part that each tile's own affine transformation already absorbs. With the tilt removed, the radial term matches the grid calibration within 2\% on \textit{Lacemaker} and 6\% on \textit{Joseph}, and is about 20\% lower on \textit{Christ} (\cref{tab:grid,fig:grid}). The three parts leave only .03--.08\,px of the lens unexplained.

\begin{table}[t]
\centering\small\setlength{\tabcolsep}{3pt}
\resizebox{\linewidth}{!}{%
\begin{tabular}{lcccc}
\toprule
 & $k_1$ ($10^{-8}$\,px$^{-2}$) & vs.\ grid & tilt (px) & unexplained (px) \\
\midrule
grid calibration & 3.44 / 3.91 & -- & -- & -- \\
\textit{Lacemaker} & 3.37 & $-2$\% & 1.16 & .078 \\
\textit{Christ} & 2.67 & $-22$\% & 1.28 & .034 \\
\textit{Joseph} & 3.24 & $-6$\% & .58 & .068 \\
\bottomrule
\end{tabular}
}
\caption{\textbf{Our lens against the lab grid calibration.} $k_1$: radial term of the 12-tile lens after the tilt and the affine are removed, with the sign of a distortion model. \emph{vs.\ grid}: relative to $3.44\times10^{-8}$ (25\,cm). \emph{Tilt}: largest displacement of the tilt part at the tile corners. \emph{Unexplained}: rms of the lens left after the radial, tilt and affine parts.}
\label{tab:grid}
\end{table}

\section{Cross-Modal Tile Retrieval}
\label{sec:supp_retrieval}

We test whether other coarse searches find the tiles as well as DINO, measured as the share of tiles whose best (R@1) or top-three (R@3) candidate lies within 0.3 tile of the final position. We compare DINO with phase correlation, the coarse step of Conover \etal~\cite{Conover15}, Sobel-gradient NCC, mutual information and NetVLAD~\cite{Arandjelovic16} (\cref{tab:retrieval}), each searching the color image at a fine enough step that no method misses a tile because of the search grid. DINO retrieves best on Christ, phase correlation on Lacemaker and Joseph. In the full pipeline every method still places all tiles, because candidate verification and the recovery of failed tiles (\cref{sec:method_rescue}) absorb the misses; DINO places the most tiles directly on Christ (139, against 100--133) and runs faster than NetVLAD (12 against 59 minutes).

\begin{table}[h]
\centering\small\setlength{\tabcolsep}{4pt}
\begin{tabular}{lccccc}
\toprule
 & DINO & Phase & Sobel & MI & NetVLAD \\
\midrule
Lacemaker & .75/.85 & \textbf{.88/.91} & .58/.65 & .47/.56 & .31/.38 \\
Christ    & \textbf{.87/.89} & .76/.78 & .67/.71 & .57/.64 & .63/.76 \\
Joseph    & .49/.58 & \textbf{.73/.77} & .42/.50 & .23/.29 & -- \\
\bottomrule
\end{tabular}
\caption{\textbf{Cross-modal tile retrieval}, R@1 / R@3: a hit is within 0.3 tile short side of the final placement. DINO's candidates are read on a grid of 1/8 tile; a finer grid does not change them. The other methods are evaluated densely. All methods share one peak rule here, so DINO's R@1 differs slightly from the top-1 of \cref{sec:exp_coarse}, which takes the peaks of DINO's own map. NetVLAD on Joseph did not finish within our limit of 2 hours per painting, in two attempts (--).}
\label{tab:retrieval}
\end{table}

\section{Matchers on a Held-Out Painting}
\label{sec:supp_matchers}

We test whether the matcher choice holds on a painting it was not chosen on. The matcher was chosen on Christ; the main text adds Lacemaker. \Cref{tab:matchers_joseph} repeats the comparison on Joseph with the same protocol (\cref{sec:exp_matchers}). eLoFTR and EDM again lead and are level. The SuperPoint-based matchers place every tile but are less accurate, while XFeat, MINIMA, MatchAnything and SIFT miss or misplace tiles; RoMa places all tiles but about half at the wrong scale.

\begin{table}[h]
\centering\small\setlength{\tabcolsep}{4pt}
\begin{tabular}{lccc}
\toprule
Matcher & Tiles & Med. & $\le$1\,px \\
\midrule
eLoFTR~\cite{Wang24eloftr} & \textbf{150} & .46 & 72\% \\
EDM~\cite{Li25edm} & \textbf{150} & \textbf{.45} & \textbf{73\%} \\
SP+LightGlue~\cite{DeTone18,Lindenberger23} & \textbf{150} & .82 & 58\% \\
SP+SuperGlue~\cite{DeTone18,Sarlin20} & \textbf{150} & .76 & 60\% \\
MINIMA~\cite{Ren25minima} & 142 & .85 & 56\% \\
XFeat+LighterGlue~\cite{Potje24} & 145 & 1.09 & 47\% \\
MatchAnything~\cite{He25matchanything} & 113 & 1.40 & 42\% \\
SIFT+LightGlue~\cite{Lowe04,Lindenberger23} & 142 & .84 & 54\% \\
SIFT+NN~\cite{Lowe04} & 103 & 4.00 & 27\% \\
RoMa~\cite{Edstedt24roma} & 73 & 4.00 & 43\% \\
\bottomrule
\end{tabular}
\caption{\textbf{Matchers on Joseph}, held out from the matcher choice. Columns as in \cref{tab:matchers}: \emph{Tiles} placed correctly out of 150, median window error (px), and share of windows within 1\,px, on the fixed window set.}
\label{tab:matchers_joseph}
\end{table}

\section{Agreement Maps with the Independent Registration}
\label{sec:supp_ccmaps}
\begin{figure*}[!t]
  \centering
  \includegraphics[width=\textwidth,height=.9\textheight,keepaspectratio]{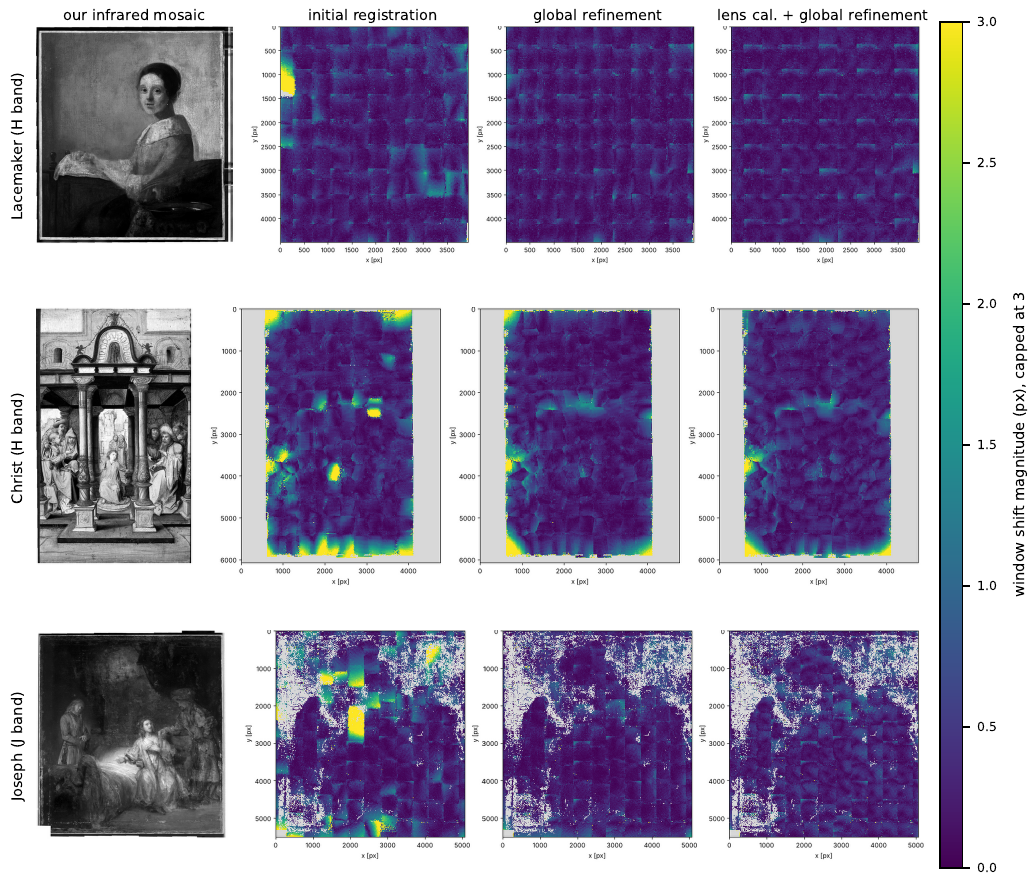}
  \caption{\textbf{Window cross-correlation maps against the independent registration} (Conover \etal~\cite{Conover15}): shift magnitude in $16\times16$\,px windows, capped at 3\,px; gray: no reliable correlation peak (smooth or dark regions). Left: our final infrared mosaic, for orientation; images courtesy National Gallery of Art, Washington. The other columns are as in \cref{tab:conover}.}
  \label{fig:ccmaps}
\end{figure*}

We map where our mosaics and the independent registration disagree. \Cref{fig:ccmaps} shows the window shift between each of our mosaics and the reference mosaic of Conover \etal~\cite{Conover15}: the same $16\times16$\,px window cross-correlation whose median and 95th percentile are given in \cref{tab:conover}. Global refinement removes the large local disagreements of the initial registration; what remains is concentrated along the tile boundaries, where the two methods treat the overlaps differently: the reference registers each tile on its own and does not use the overlaps (\cref{sec:exp_conover}).

\section{Full Mosaics}
\label{sec:supp_full}
\begin{figure*}[p]
  \centering
  \includegraphics[width=\textwidth,height=.9\textheight,keepaspectratio]{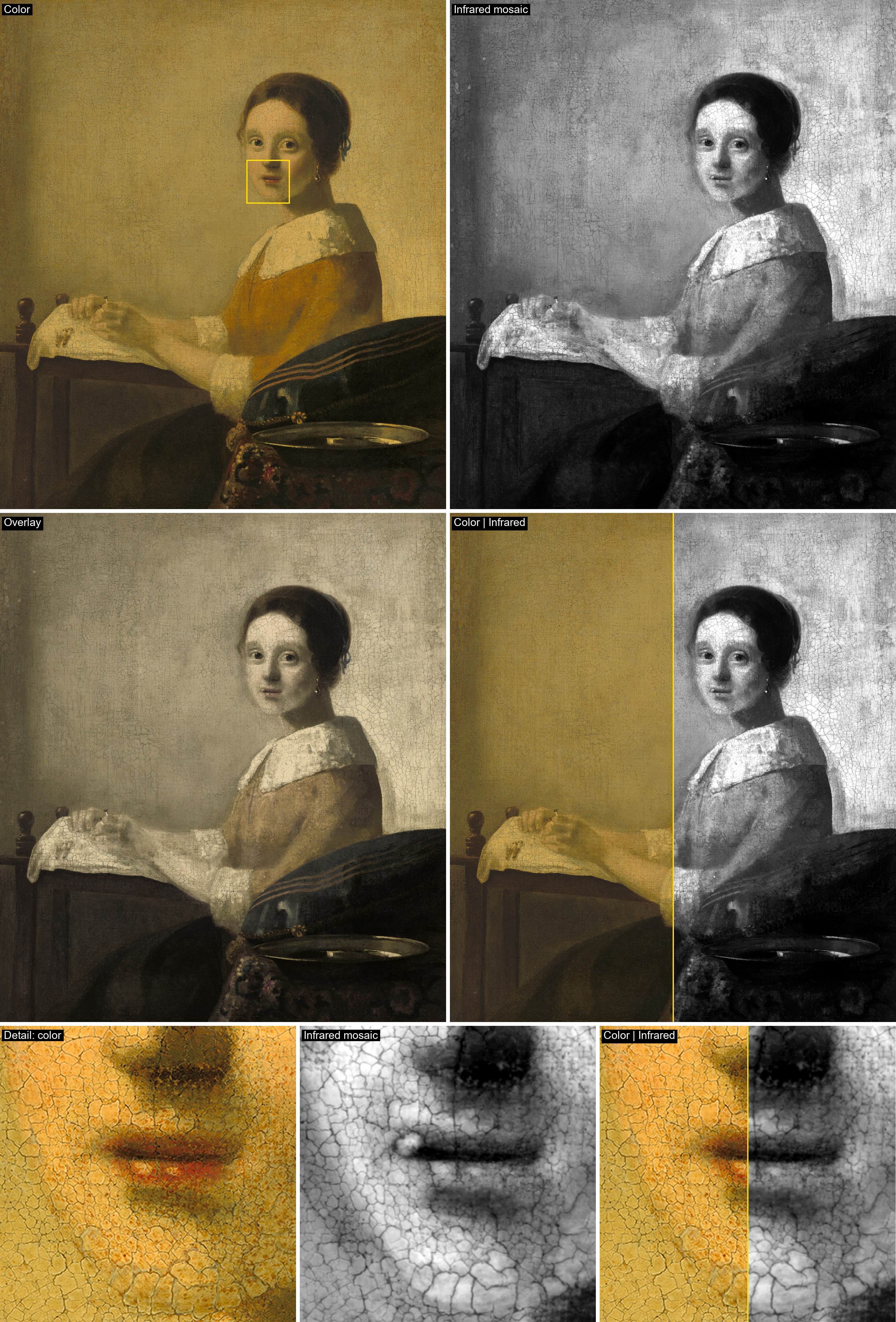}
  \caption{\textbf{\textit{The Lacemaker}}, Anonymous Artist, c.~1925, oil on canvas, courtesy National Gallery of Art, Washington; full painting. Top: color image and registered infrared mosaic (J band). Middle: 50/50 overlay, and the color image left of the yellow line with the infrared mosaic right of it. Bottom: the yellow box at full resolution, as color image, infrared mosaic and split view.}
  \label{fig:supp_lacemaker}
\end{figure*}

\begin{figure*}[p]
  \centering
  \includegraphics[width=\textwidth,height=.9\textheight,keepaspectratio]{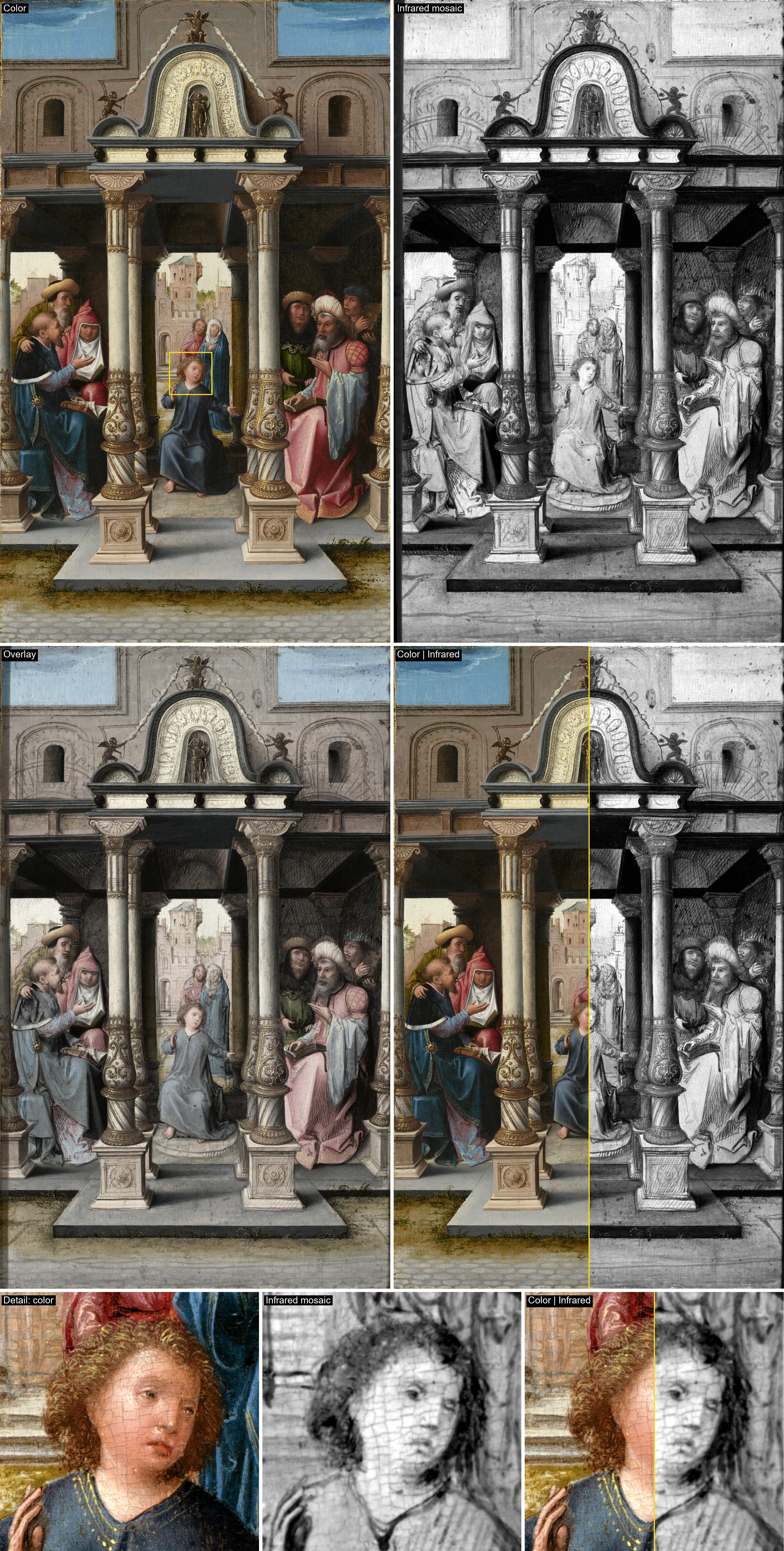}
  \caption{\textbf{\textit{Christ among the Doctors}}, Bernard van Orley, c.~1513, oil on panel, courtesy National Gallery of Art, Washington; full painting. Top: color image and registered infrared mosaic (H band). Middle: 50/50 overlay, and the color image left of the yellow line with the infrared mosaic right of it. Bottom: the yellow box at full resolution, as color image, infrared mosaic and split view.}
  \label{fig:supp_christ}
\end{figure*}

\begin{figure*}[p]
  \centering
  \includegraphics[width=\textwidth,height=.9\textheight,keepaspectratio]{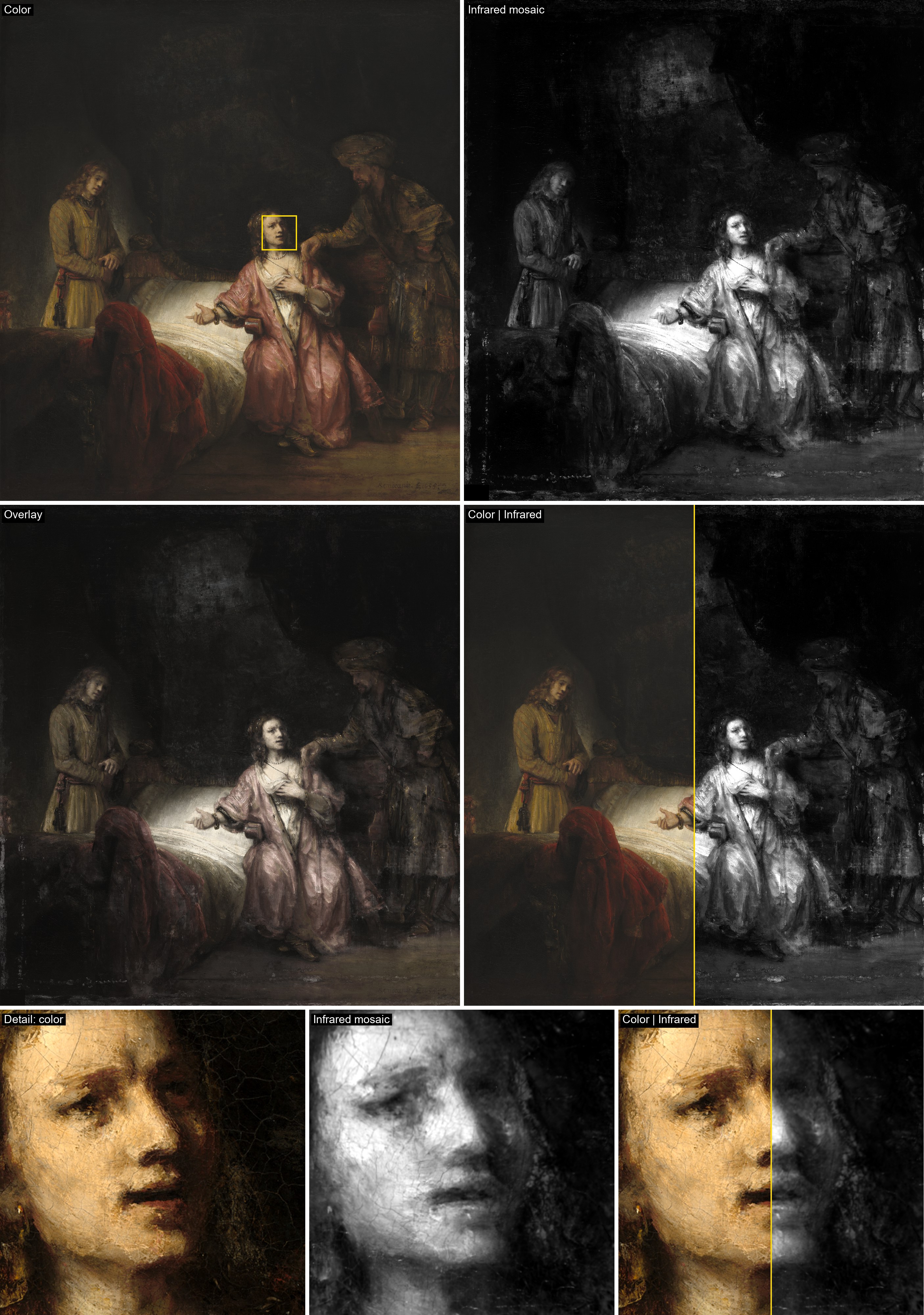}
  \caption{\textbf{\textit{Joseph Accused by Potiphar's Wife}}, Rembrandt van Rijn, 1655, oil on canvas, courtesy National Gallery of Art, Washington; full painting. Top: color image and registered infrared mosaic (J band). Middle: 50/50 overlay, and the color image left of the yellow line with the infrared mosaic right of it. Bottom: the yellow box at full resolution, as color image, infrared mosaic and split view.}
  \label{fig:supp_joseph}
\end{figure*}

\Cref{fig:supp_lacemaker,fig:supp_christ,fig:supp_joseph} show each painting in full with its final mosaic (lens calibration and global refinement), as color image, infrared mosaic, a 50/50 overlay and a split view, with one detail at full resolution. The images are reduced for size; all panels of a painting share one crop.

\end{document}